\pdfoutput=1
\documentclass[9pt,conference]{IEEEtran}
\IEEEoverridecommandlockouts

\usepackage{cite}
\usepackage{amsmath,amssymb,amsfonts}
\usepackage{algorithmic}
\usepackage{graphicx}
\usepackage{textcomp}
\usepackage{xcolor}
\usepackage{booktabs}
\usepackage{placeins}
\usepackage{float}
\usepackage{url}
\usepackage{eso-pic}
\AddToShipoutPictureFG*{\AtPageLowerLeft{\put(\LenToUnit{0.5\paperwidth},\LenToUnit{0.42in}){\makebox[0pt][c]{\parbox{\textwidth}{\centering\footnotesize \copyright\,2026 IEEE. Personal use of this material is permitted. Permission from IEEE must be obtained for all other uses, in any current or future media, including reprinting/republishing this material for advertising or promotional purposes, creating new collective works, for resale or redistribution to servers or lists, or reuse of any copyrighted component of this work in other works.}}}}}

\begin{document}

\title{Syllable-based Tokenization Improves Robustness for Atypical Speech}

\author{\IEEEauthorblockN{Christopher Witzl, Tobias Bocklet, Korbinian Riedhammer}
\IEEEauthorblockA{\textit{Technische Hochschule N\"urnberg Georg Simon Ohm} \\
N\"urnberg, Germany \\
\{christopher.witzl, tobias.bocklet, korbinian.riedhammer\}@th-nuernberg.de}
}

\maketitle

\begin{abstract}
Subword tokenizers for end-to-end speech recognition are commonly orthographic (i.e., byte-pair- or character-based) and reused across encoder/decoder sizes, while the use of phonologically-grounded (e.g., syllable-based) units and scaling effects remain underexplored.
We fine-tune German wav2vec 2.0 encoder-only CTC models on read speech (i.e., Common Voice and Spoken Wikipedia) and evaluate both regular conversational and on six atypical speech corpora.
The results suggest that phonological granularity is gated by encoder capacity.
At 300M, the standard byte-pair baseline and the best syllable-based tokenizers yield a similar WER; however, at 1B, the syllable-based tokenizers improve while the baseline degrades.
Tokenizer vocabulary size does not co-scale: a small vocabulary is optimal at 1B.
We frame this as a double dissociation across encoder sizes, and give an inexpensive in-domain predictor of which tokenizers benefit from scale.
\end{abstract}

\begin{IEEEkeywords}
automatic speech recognition, tokenization, CTC, out-of-domain robustness, atypical speech
\end{IEEEkeywords}

\section{Introduction}
Adapting automatic speech recognition (ASR) to pathological or atypical speech is often done by fine-tuning a general purpose end-to-end (e2e) system, since labeled in-domain data is too scarce to train from scratch, and the lack of in-domain language models favors lexicon-free decoding.
Fine-tuning is typically done on self-supervised (SSL) speech encoders with a single linear connectionist-temporal-classification (CTC) head, since decoder-based systems such as Whisper or acoustically conditioned LLMs tend to remove hesitations, restarts and other vocalizations.

In this regime, most of the model is fixed by the pretrained encoder.
The subword tokenizer, however, remains a free design choice, and is commonly an orthographic byte-pair vocabulary that is trained in advance and reused unchanged across encoder sizes.
We ask whether a finer, phonologically motivated unit -- a syllable that follows the sound structure of a word rather than an orthographic byte-pair piece -- is the better choice here, and whether that choice interacts with encoder capacity.
We study German with the Omnilingual ASR wav2vec 2.0 encoders at 300M and 1B parameters \cite{omnilingualasrteam2025omnilingualasropensourcemultilingual}, a single linear CTC head \cite{graves2006ctc} and greedy decoding without a language model.
All systems are fine-tuned on read speech (Common Voice and Spoken Wikipedia), so the six clinical and atypical-speech corpora and the conversational dialogs we evaluate on are all out of domain.
We find that the better granularity is set by encoder capacity: the phonetically motivated syllable-based units improve only at 1B.
The tokenizer vocabulary optimum, in turn, does not grow with capacity, opposite to the expectation inherited from text models (Sec.~\ref{sec:related}).

Our contributions are the following.
We establish, with a controlled granularity-by-capacity-by-vocabulary sweep, a crossover at the near-optimal vocabulary 512: averaged over the six corpora the byte-pair baseline and the syllable tokenizers differ by only 2.5 word-error-rate (WER) points at 300M (german-BPE 39.3 vs.\ soft-syllable-BPE 41.8), whereas at 1B every finer family improves and surpasses the baseline (Fig.~\ref{fig:crossover}); the pattern replicates on conversational dialogs as a second, independent out-of-domain mode.
We characterize the byte-pair baseline (german-BPE) as the family that fails to scale: it is the only family whose mean WER degrades at every tokenizer vocabulary size, and the only one to degrade at the near-optimal tokenizer vocabulary, an effect a held-in probe attributes to capacity under-utilization rather than under-training.
We give an inexpensive in-domain predictor: a tokenizer's training-corpus tokens per word (TPW; measured before any evaluation) predicts the 300M-to-1B gain at Spearman $+0.84$ (Fig.~\ref{fig:fertility}).
We show that tokenizer vocabulary size does not co-scale with capacity: a small tokenizer vocabulary is optimal at 1B, while at 300M no size is consistently best.
Finally, we localize the syllable advantage on a dementia corpus with per-subtest and per-severity analyses: it is largest on the clinically defining motor-speech tasks, where the syllable head retains substantially lower error than an off-the-shelf billion-parameter multilingual model (Fig.~\ref{fig:pdc}).

\section{Related Work}
\label{sec:related}

\subsection{Tokenization for end-to-end ASR}
End-to-end ASR systems emit subword units -- byte-pair \cite{sennrich2016bpe} or unigram/SentencePiece \cite{kudo2018subword,kudo2018sentencepiece} pieces -- which avoid the out-of-vocabulary problem of word units while modeling longer context than characters.
Subword regularization, which samples alternative segmentations during training, improves attention- and CTC-based end-to-end ASR \cite{drexler2019subword} and scales to large transducer systems \cite{lakomkin2020subword}, and BPE-dropout adapts the same idea from machine translation \cite{provilkov2020bpedropout,laptev2021bpedropout}.
A smaller line of work asks how large the tokenizer vocabulary should be rather than which algorithm to use \cite{kopparapu2024vocab}, and morphologically motivated units such as Morfessor segments offer an alternative to purely statistical merges \cite{creutz2007morfessor}.
Syllable output units themselves are established for Mandarin, in attention models \cite{zhou2018syllable} and for CTC \cite{qu2017syllable}, and for Sanskrit and other Indian languages \cite{anoop2023syllable}; grapheme-vs-phoneme comparisons find orthographic units competitive \cite{sainath2018lexicon,irie2019unit}, and phonetically induced subwords derive grapheme pieces from phoneme statistics rather than from text \cite{papadourakis2021phonetic}.
Almost all of these studies fix the encoder and report a single best tokenizer; for languages using letter-based script, and in interaction with encoder capacity, syllable-respecting subwords remain comparatively unexplored.

\subsection{Self-supervised encoders and scale}
We build on the self-supervised wav2vec 2.0 encoders \cite{baevski2020wav2vec2} of Omnilingual ASR \cite{omnilingualasrteam2025omnilingualasropensourcemultilingual}, fine-tuned with a CTC head \cite{graves2006ctc}.
A common autoregressive alternative is an attention-based encoder--decoder (AED), whether its decoder is trained jointly with the encoder, as in Whisper \cite{radford2023whisper}, or is a pretrained large language model \cite{omnilingualasrteam2025omnilingualasropensourcemultilingual}.
In either case the subword tokenizer is inherited rather than a free design variable, and the decoder acts as a language model: on disordered speech AED systems are prone to hallucinated content \cite{koenecke2024careless} and favors fluent over verbatim transcripts \cite{wagner2024crisperwhisper}.
The interaction between tokenizer granularity and encoder capacity in this CTC regime is, to our knowledge, largely untested.
The expectation that larger models call for larger or coarser tokenizer vocabularies is inherited from machine-translation and language-model tokenization, where the optimal vocabulary grows with data and model scale \cite{gowda2020vocab,tao2024vocabscaling}, rather than established for speech, and in our experiments the dependence runs the other way.

\subsection{ASR for atypical and clinical speech}
Recognizing atypical speech from e.g. dysarthric, dementia-related, age-related and post-surgical voices is difficult because in-domain labeled data and language models are scarce and speaker variability is high.
Fine-tuning self-supervised encoders is the dominant recent approach: domain-adapted wav2vec 2.0 representations improve dysarthric and elderly-speech recognition \cite{hu2023sslpathological}, and the choice of pretrained model matters across pathology types and languages \cite{violeta2022ssl,hernandez2022crosslingual}.
We evaluate on German corpora spanning these conditions: the PARLO Dementia Corpus \cite{Braun_2026}, a dementia-screening corpus \cite{braun2022dementiascreening}, Parkinson's and head-and-neck pathologies (partial-resection and oral-squamous-cell-carcinoma) speech \cite{wagner2023pathological}, and an age-related elderly-voice corpus.
Work on these corpora has largely addressed detection or screening rather than the tokenizer design of the recognizer, which is our concern.

\section{Method}
\label{sec:setup}
\subsection{Encoders and fine-tuning}
We use the self-supervised Omnilingual ASR wav2vec 2.0 encoders \cite{omnilingualasrteam2025omnilingualasropensourcemultilingual} at 300M and 1B parameters, each with a single linear CTC head.
All models are fine-tuned on German read speech from Common Voice \cite{ardila2020commonvoice} and Spoken Wikipedia \cite{BaumannEtAl2019} for 20k steps and decoded greedily without a language model.
We evaluate the final checkpoint, without any model selection.
We refer to this regime as SSL+CTC throughout.
Optimization uses AdamW (peak learning rate $5\times10^{-5}$, $\beta=(0.9, 0.98)$, no weight decay) under a tri-stage schedule -- 10\% linear warmup, 40\% hold, then a 50\% exponential decay to $0.05\times$ the peak -- in bfloat16 mixed precision, with the encoder left unfrozen.
The constant effective batch is $2.3\times10^{7}$ audio samples per optimizer step ($\approx$24\,min of audio), held across the two encoder sizes by gradient accumulation; the training utterances span 2--60\,s and are normalized to zero mean and unit variance, and the two source corpora are mixed with corpus- and language-sampling exponents of $\beta = 0.5$.

\subsection{The tokenizer design space}
\label{sec:tok}
\begin{figure*}[tb]
\centering
\includegraphics[width=\linewidth]{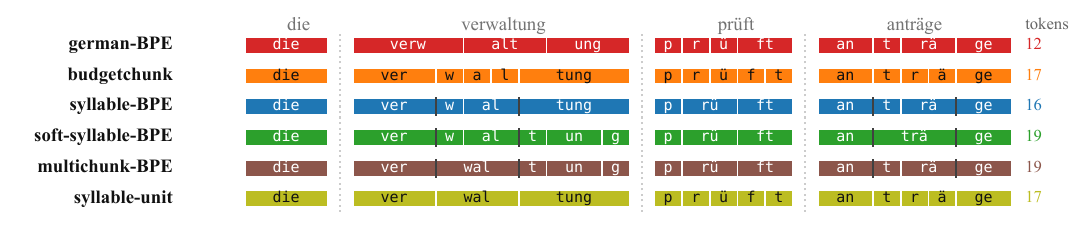}
\caption{Segmentation of a short German sentence (\emph{die Verwaltung prüft Anträge}) by six tokenizer families at vocabulary 512.
Colored blocks are tokens; dotted lines mark word boundaries; short ticks are the syllable-boundary separator emitted by the separator-based syllable families; the right column gives the token count.}
\label{fig:tokenizers}
\end{figure*}

We organize the eight tokenizer families of Table~\ref{tab:tok} along three design axes: granularity, the treatment of token boundaries relative to syllables, and whether a syllable-boundary separator token is emitted.
The BPE-named families are trained with SentencePiece~\cite{kudo2018sentencepiece} using its byte-pair-encoding model type (\texttt{bpe}, character coverage 0.9995), with forced vocabulary entries supplied as user-defined symbols; throughout, ``BPE'' denotes this SentencePiece BPE rather than word-level BPE~\cite{sennrich2016bpe} or the unigram model~\cite{kudo2018subword}.
All tokenizers are trained on the train-split transcripts of the fine-tuning corpus.
The first axis is granularity, summarized by the tokens per word (TPW, t/w) measured on the fine-tuning corpus (Common Voice and Spoken Wikipedia), which orders the families from coarse to fine in Table~\ref{tab:tok}, from 2.72~t/w for german-BPE to 6.96~t/w for omni-vocab.
The second axis is how each family places its token boundaries relative to syllable boundaries.
Throughout, syllabification relies on the German hyphenation patterns of pyphen\footnote{\url{https://pyphen.org}, with the German (\texttt{de\_DE}) Hunspell hyphenation dictionary.}, an orthographic approximation to phonological syllable boundaries.
Unlike English, German hyphenation follows spoken syllables (Sprechsilben), and errors do not concentrate at these boundaries (Table~\ref{tab:notmech}), so the effect does not hinge on exact boundary placement.
german-BPE applies BPE to raw orthographic text and ignores syllabification, so a token may span a syllable boundary.
soft-syllable-BPE (no sep) seeds the vocabulary with frequent German syllables but runs on raw text without protecting any boundary.
budgetchunk greedily packs whole syllables into chunks under a small per-chunk character budget, the knob that sets its granularity; it uses no BPE and falls back to characters.
syllable-BPE runs on pyphen-syllabified text with the syllable separator protected, a hard boundary that keeps syllables intact.
soft-syllable-BPE uses the same syllabified, syllable-seeded input but leaves the separator unprotected, a soft boundary across which merges may form or split.
multichunk-BPE uses the same soft-syllabified input as soft-syllable-BPE but seeds the vocabulary predominantly with frequent multi-syllable chunks (60, alongside 40 single syllables), so its merges start from cross-syllable units.
syllable-unit is non-BPE: its vocabulary is whole syllables, a word-boundary space token and a single-character fallback for out-of-inventory syllables, so a token never crosses a syllable boundary and no separator is needed.
omni-vocab is the off-the-shelf multilingual character vocabulary ($\sim$10k symbols), the finest level.
For the soft-syllable-BPE pair (with and without the separator) the seed is the 100 most frequent multi-character German syllables, which cover about 53\% of syllable occurrences in the training corpus and fit even the smallest (256) vocabulary; it is held fixed for both families and across all sizes, and not tuned on evaluation data.
The third axis is the separator token, emitted by syllable-BPE, soft-syllable-BPE and multichunk-BPE and absent from the others.
Independently of these axes, each family is built and evaluated at four tokenizer vocabulary sizes -- 256, 512, 1024 and 2048 -- a second control on granularity; the TPW values in Table~\ref{tab:tok}, and those quoted in this section, are at vocabulary 512.
Figure~\ref{fig:tokenizers} illustrates these distinctions on a short sentence segmented at vocabulary 512: the separator-based syllable families emit a separator at each syllable boundary, while the non-BPE syllable-unit instead falls back to characters on rare syllables.
Because the families differ along several axes at once, we compare families rather than isolate a single axis; the soft-syllable-BPE and soft-syllable-BPE (no sep) pair shares its syllable seed and 88\% of its pieces at vocabulary 512, and differs mainly in the separator, a partial control.

\begin{table}[tb]
\caption{The eight tokenizer families along the design axes: segmentation basis, whether byte-pair merges are used (BPE), whether a syllable-boundary separator is emitted (Sep), and tokens per word (TPW, t/w) at vocabulary 512 on the fine-tuning corpus (Common Voice and Spoken Wikipedia). Families are ordered coarse to fine; omni-vocab is the fixed off-the-shelf character vocabulary.}
\label{tab:tok}
\centering
\footnotesize
\setlength{\tabcolsep}{4pt}
\begin{tabular}{@{}llccc@{}}
\toprule
Family & Basis & BPE & Sep & TPW \\
\midrule
german-BPE            & orthographic        & \checkmark & $-$        & 2.72 \\
soft-syll.\ (no sep)  & raw, seeded         & \checkmark & $-$        & 3.51 \\
budgetchunk           & syllable chunks     & $-$        & $-$        & 3.71 \\
syllable-BPE          & syllabified, hard   & \checkmark & \checkmark & 3.83 \\
syllable-unit         & syllable inventory  & $-$        & $-$        & 4.11 \\
multichunk-BPE        & syllabified, chunks & \checkmark & \checkmark & 4.23 \\
soft-syllable-BPE     & syllabified, soft   & \checkmark & \checkmark & 4.55 \\
omni-vocab            & character           & $-$        & $-$        & 6.96 \\
\bottomrule
\end{tabular}
\end{table}

\section{Data}
\label{sec:data}
We evaluate out-of-domain on six German clinical and atypical-speech corpora, grouped below by the type of impairment, and on conversational dialogs as a second, independent out-of-domain mode; abbreviations in parentheses are used throughout.
\emph{Cognitive--linguistic:} the PARLO Dementia Corpus (PDC) \cite{Braun_2026} records controls and speakers with mild cognitive impairment or Alzheimer's disease across eight elicitation subtests, ranging from canonical story reading and picture description through confrontation naming to motor diadochokinetic repetition; the dementia-screening corpus (NSC) \cite{braun2022dementiascreening} adds semi-structured interviews and short cognitive-test items.
\emph{Motor:} speakers with Parkinson's disease (Park), whose hypokinetic dysarthria degrades articulation and prosody, together with age-matched controls, reading a phonetically rich passage \cite{wagner2023pathological}.
\emph{Structural (head and neck):} the partial-resection corpus (TeilRes) -- 85 patients (mean age $60.7\pm9.7$; 10 female, 75 male) recorded reading the phonetically balanced ``Der Nordwind und die Sonne'' passage after a partial laryngeal resection that preserves at least one vocal fold -- and the oral-cancer corpus (OSCC), speakers with oral squamous-cell carcinoma recorded shortly after tumor resection \cite{wagner2023pathological}.
\emph{Age-related voice:} the elderly-voice corpus (AltStm), 110 speakers (mean age $75.7\pm9.6$; 79 female, 31 male) reading the same passage \cite{wagner2023pathological}.
As the second, unrelated out-of-domain mode we use spontaneous conversational dialogs from Verbmobil \cite{wahlster2000verbmobil}, scored against orthographic references.
As external baselines we run the size- and paradigm-matched CTC systems xlsr-53-german \cite{conneau2021xlsr} and mms-1b-all \cite{pratap2024mms}, the encoder-decoder whisper-small \cite{radford2023whisper}, and the off-the-shelf Omnilingual ASR CTC models at 300M and 1B applied zero-shot, without any German fine-tuning.
Table~\ref{tab:corpora} lists their sizes.

\begin{table}[t]
\caption{Evaluation corpora: speakers, utterances and audio duration. The six clinical corpora are out of domain relative to the read-speech fine-tuning data; Verbmobil is the second, conversational out-of-domain mode.}
\label{tab:corpora}
\centering
\footnotesize
\begin{tabular}{@{}l r r r@{}}
\toprule
Corpus & Speakers & Utterances & Hours \\
\midrule
PDC        & 208 & 1602    & 19.9 \\
TeilRes    & 85  & 85      & 1.5 \\
AltStm     & 110 & 110     & 1.7 \\
NSC       & 162 & 1107    & 5.1 \\
OSCC       & 52  & 52      & 0.9 \\
Park       & 138 & 176     & 2.3 \\
Verbmobil  & --  & 19{,}298 & 24.4 \\
\bottomrule
\end{tabular}
\end{table}

\subsection{Metrics and scoring}
All audio is resampled to 16\,kHz mono.
Recordings longer than one minute -- the PDC and NSC elicitation and interview audio -- are split into segments of at most 60\,s (Silero voice-activity detection, or fixed windows for the read-text material), decoded independently and concatenated per recording; decoding is greedy throughout, with no language model.
We report WER and character error rate (CER), computed as word- and character-level Levenshtein distances, under a digit-to-word reference normalization applied identically to hypothesis and reference so that number formatting and tokenizer-specific digit handling do not confound the cross-tokenizer comparison.
Mean WER over the six corpora is the unweighted average of the six per-corpus WERs.
The diadochokinetic (DDK) repetition subtests are scored against the single canonical target unit, both as exact-unit recovery (WER) and as a best fuzzy-substring match (CER, capped at 100\%), and for NSC we aggregate over its lexical subtests (excluding three non-lexical rapid-sequence subtests).

\section{Results}
\label{sec:results}

\subsection{Granularity is flat at 300M but crosses over at 1B}
\begin{figure}[tb]
\centering
\includegraphics[width=\linewidth]{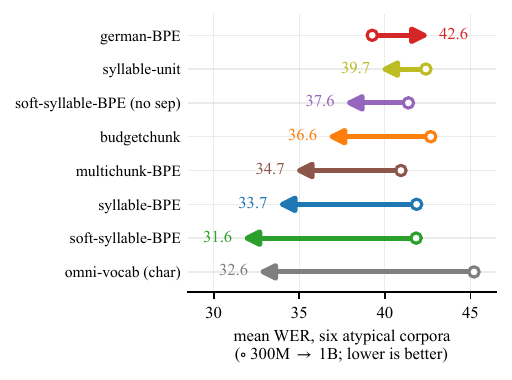}
\caption{Granularity-by-capacity double dissociation (vocabulary 512), for all eight tokenizer families: each arrow runs from a family's mean WER over the six atypical corpora at 300M (open circle) to its value at 1B (arrowhead).}
\label{fig:crossover}
\end{figure}

At 300M the choice of granularity has at most a small effect: averaged over the six corpora the byte-pair baseline and the syllable tokenizers fall within about 2.5 WER points, and the baseline is in fact marginally ahead (german-BPE 39.3 vs.\ soft-syllable-BPE 41.8 at vocabulary 512).
A larger encoder reverses this.
Because the same corpora favor the baseline at 300M and the syllable families at 1B, this reversal cannot stem from a static bias of the test material.
At 1B every finer family improves while the byte-pair baseline does not: at vocabulary 512 soft-syllable-BPE drops from 41.8 to 31.6 WER ($-10.2$) and syllable-BPE from 41.9 to 33.7, whereas german-BPE rises from 39.3 to 42.6.
The two regimes cross (Fig.~\ref{fig:crossover}): the rank correlation between training-corpus TPW and mean WER changes from near zero at 300M to strongly negative at 1B, and at 1B the per-corpus best family is a finer one on all six corpora -- a syllable family on five, the character-level omni-vocab on the sixth.
We read this as a double dissociation between two encoder sizes rather than a continuous scaling law (Sec.~\ref{sec:limitations}); the direction also holds on CER, with smaller magnitudes.
Neither test-set sampling nor the training seed accounts for this pattern.
Paired bootstrap 95\% CIs (Table~\ref{tab:cis}) exclude zero for every contrast above, and the interaction is positive on each corpus (smallest on Park, 6.8 [5.5; 8.2]).
Two additional seeds for the four vocabulary-512 cells (eight replicate runs) reproduce the crossover direction in 3/3 seeds, with soft-syllable-BPE leading german-BPE by 3.4--11.0 WER at 1B and trailing by 0.7--2.6 at 300M (interaction 4.1--13.5), so that only the magnitude, not the direction, varies with the seed.
The crossover replicates in two further finer families (Fig.~\ref{fig:crossover}): multichunk-BPE, a frequency-chunk variant of soft-syllable-BPE, improves from 40.9 to 34.7 WER at vocabulary 512, while the non-BPE syllable-unit improves only weakly, from 42.4 to 39.7; we return to this contrast in Sec.~\ref{sec:atypical}.

\subsection{The byte-pair baseline fails to scale}
German-BPE is the only family whose mean WER over the six corpora degrades at every tokenizer vocabulary size ($-8.9$, $-3.4$, $-0.4$, $-0.9$ at 256/512/1024/2048), and at the near-optimal tokenizer vocabulary 512 it is the only family to degrade at all.
At 1024 and 2048 a single finer family can also lose -- soft-syllable-BPE (no sep), at both sizes -- but only german-BPE does so across the whole sweep.
The regression is not an under-training artifact: a held-in probe locates the mechanism in capacity under-utilization rather than over-fitting -- german-BPE is the only family whose \emph{training} WER rises from 300M to 1B (9.4 to 11.6) while its train--test gap shrinks (6.1 to 3.8), whereas every finer family fits the training data better at 1B.
Coarse units thus appear to leave part of the larger encoder's capacity unused rather than over-used.

\subsection{In-domain tokens per word predict the capacity gain}
\begin{figure}[tb]
\centering
\includegraphics[width=\linewidth]{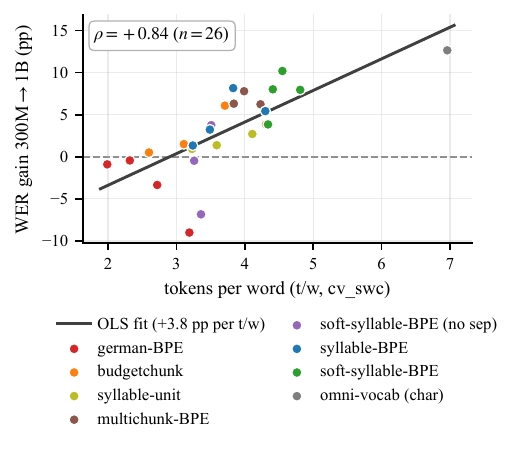}
\caption{In-domain tokenizer tokens per word (TPW) predicts the 300M-to-1B WER gain (Spearman $+0.84$).}
\label{fig:fertility}
\end{figure}

The 300M-to-1B WER gain is well predicted by a quantity computed before any evaluation: the tokenizer's TPW on the training corpus.
Across the tokenizer configurations (family and vocabulary size), the gain is rank-correlated with TPW at Spearman's $\rho = +0.84$ (Fig.~\ref{fig:fertility}).
This association does not hinge on any single corpus or on the endpoint families: it persists under leave-one-corpus-out and after excluding the coarsest and finest families.
The correlation holds over all tokenizer configurations, including the two further finer families ($\rho = +0.84$).
TPW is therefore an inexpensive a-priori signal for whether a tokenizer will benefit from a larger encoder.

\subsection{Tokenizer vocabulary size does not co-scale with capacity}
A larger encoder does not call for a larger tokenizer vocabulary.
A vocabulary of 512 is the near-universal optimum, and growing it to 2048 raises WER in every family-by-encoder sweep but one (the byte-pair baseline at 1B, already flat) (Table~\ref{tab:grid}); for soft-syllable-BPE at 1B the sweep over 256/512/1024/2048 reads 34.2/31.6/35.2/39.5, with the optimum at 512.
The two added finer families keep this profile: multichunk-BPE's 1B mean rises monotonically with vocabulary above 256 (34.2/34.7/36.1/37.6, its only departure being a marginal 0.5-point edge at 256), and syllable-unit favors 512 over 2048 (39.7 vs.\ 44.4); neither benefits from a larger tokenizer vocabulary at 1B.
This is the opposite of the expectation, carried over from machine translation, that more capacity should use a larger tokenizer vocabulary.

\section{Where the crossover matters: atypical speech}
\label{sec:atypical}
\begin{figure}[tb]
\centering
\includegraphics[width=\linewidth]{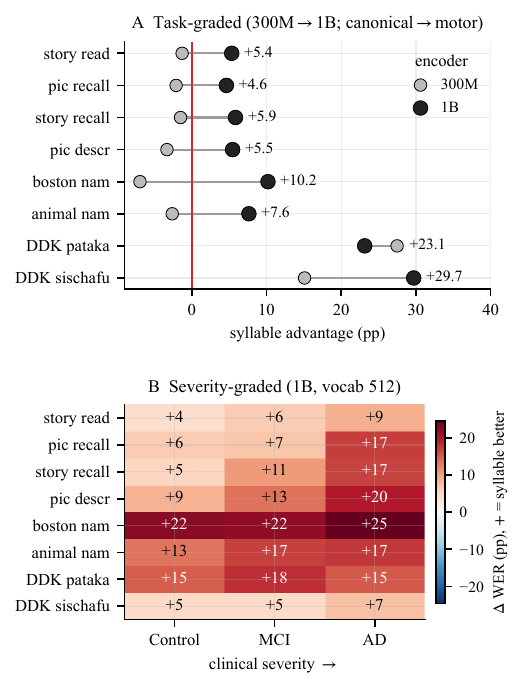}
\caption{Syllable advantage (WER(german-BPE)$-$WER(soft-syllable-BPE)) on the PDC dementia corpus: (A) per subtest, 300M vs.\ 1B; (B) per subtest and clinical group, at 1B. Positive means syllable better.}
\label{fig:pdc}
\end{figure}

At 1B the gain on atypical speech is best read as robustness: both families lose accuracy as the speech becomes harder to understand, but the syllable tokenizers degrade more slowly than the byte-pair baseline, so their advantage widens where the material is most demanding.
The PARLO Dementia Corpus exposes this along two axes -- eight subtests from canonical reading to motor diadochokinetic (DDK) repetition, and three clinical-severity groups -- and the syllable advantage, near zero at 300M, turns positive on every subtest once 1B unlocks it and grows toward the motor tasks and the most impaired speakers (Fig.~\ref{fig:pdc}).

\paragraph{The advantage widens with severity}
From controls through mild cognitive impairment (MCI) to Alzheimer's disease (AD) both families lose accuracy, but german-BPE loses more, so the syllable advantage grows with severity -- roughly doubling in WER and nearly tripling in CER from controls to Alzheimer's disease (Table~\ref{tab:severity}).

\begin{table}[tb]
\caption{Severity gradient on PDC (1B, vocabulary 512). Positive advantage means syllable better; the last two columns index each group's advantage to the control advantage.}
\label{tab:severity}
\centering
\footnotesize
\setlength{\tabcolsep}{3.5pt}
\begin{tabular}{@{}l cc cc cc cc@{}}
\toprule
 & \multicolumn{2}{c}{german-BPE} & \multicolumn{2}{c}{soft-syllable-BPE} & \multicolumn{2}{c}{advantage} & \multicolumn{2}{c}{$\times$\,control} \\
\cmidrule(lr){2-3}\cmidrule(lr){4-5}\cmidrule(lr){6-7}\cmidrule(lr){8-9}
Group & WER & CER & WER & CER & WER & CER & WER & CER \\
\midrule
Control & 35.7 & 17.9 & 28.0 & 12.0 & $+7.7$ & $+5.9$ & 1.0 & 1.0 \\
MCI & 48.5 & 29.7 & 37.4 & 19.5 & $+11.1$ & $+10.3$ & 1.4 & 1.8 \\
AD & 63.6 & 45.2 & 47.5 & 27.8 & $+16.1$ & $+17.5$ & 2.1 & 3.0 \\
\bottomrule
\end{tabular}
\end{table}

\paragraph{It is largest on motor speech}
On the diadochokinetic repetition tasks characteristic of disordered speech, coarse and word-level systems --including the off-the-shelf billion-parameter Omnilingual ASR model-- climb toward the error ceiling on sischafu, and on pataka the zero-shot model has the highest CER, while the syllable head stays far below on both (Table~\ref{tab:ddk}).
DDK-WER requires exact recovery of the target unit, so near-ceiling values reflect the strict criterion; the CER preserves the same ordering (43.3 vs.\ 19.0 on sischafu).
All advantages in Tables~\ref{tab:severity}--\ref{tab:composition} have bootstrap 95\% CIs excluding zero (narrowest: the composition gap of syllable-BPE, 2.1 [1.6; 2.5]).

\begin{table}[tb]
\caption{Motor (DDK) repetition on PDC (1B, vocabulary 512; WER / CER).}
\label{tab:ddk}
\centering
\footnotesize
\setlength{\tabcolsep}{4pt}
\begin{tabular}{@{}l ccc@{}}
\toprule
DDK task & Omnilingual ASR (0-shot) & german-BPE & soft-syllable-BPE \\
\midrule
sischafu & 99.5 / 41.0 & 98.5 / 43.3 & 66.8 / 19.0 \\
pataka & 33.2 / 15.4 & 47.0 / 12.4 & 21.3 / 7.1 \\
\bottomrule
\end{tabular}
\end{table}

\paragraph{Granularity and BPE composition have distinct effects}
The non-BPE syllable-unit isolates the two factors: it scales in the crossover direction but, at 1B, trails the BPE-composed syllable families by 6 to 8 points (Table~\ref{tab:composition}), so syllable-level granularity accounts for the crossover direction, while the size of the 1B gain comes from the BPE merge that composes frequent syllable sequences.

\begin{table}[tb]
\caption{Granularity versus composition (mean WER over the six corpora, vocabulary 512). $\Delta$ is the 300M$\to$1B change (negative $=$ improvement); gap is the 1B WER above the best byte-pair-composed family (soft-syllable-BPE).}
\label{tab:composition}
\centering
\footnotesize
\begin{tabular}{@{}l cc cc@{}}
\toprule
Tokenizer & 300M & 1B & $\Delta$ & gap \\
\midrule
syllable-unit (non-BPE) & 42.4 & 39.7 & $-2.7$ & $+8.1$ \\
syllable-BPE & 41.9 & 33.7 & $-8.2$ & $+2.1$ \\
soft-syllable-BPE & 41.8 & 31.6 & $-10.2$ & $0.0$ \\
\bottomrule
\end{tabular}
\end{table}

\paragraph{What the advantage is not}
Three narrower explanations are not supported by the data (Table~\ref{tab:notmech}).
It is not an under-trained-output-row effect: the CTC head compensates rare and long token rows with larger weight norm, and per-token out-of-domain error is flat in training frequency.
It is not localized at syllable boundaries: at matched TPW a boundary-respecting orthographic tokenizer relocates errors no differently than german-BPE.
What does shift is calibration -- german-BPE's emission confidence degrades most under domain shift -- consistent with a broad, granularity-driven robustness margin rather than a single narrow mechanism.

\begin{table}[tb]
\caption{Ruling out narrower explanations for the syllable advantage (out of domain on PDC, vocabulary 512).}
\label{tab:notmech}
\centering
\footnotesize
\setlength{\tabcolsep}{4pt}
\begin{tabular}{@{}p{0.24\columnwidth} p{0.30\columnwidth} p{0.36\columnwidth}@{}}
\toprule
Candidate driver & Signature if it held & Observed \\
\midrule
Under-trained output rows & Spearman(train freq, OOD error) $\ll 0$ & $-0.08$ [$-0.16$; $0.01$] -- flat (does not hold) \\
Errors at syllable boundaries & boundary/intra error ratio $\gg 1$ & german-BPE $0.76 \approx$ matched-TPW budgetchunk $0.74$ (both $<1$; does not hold) \\
Calibration degrades under shift & german ECE shift $\gg$ syllable & german-BPE $+0.015$ vs.\ syllable-BPE $+0.003$ -- holds \\
\bottomrule
\end{tabular}
\end{table}

\section{Robustness across vocabulary and domain}
The robustness of the syllable units extends beyond a single tokenizer vocabulary size and a single out-of-domain mode.
Table~\ref{tab:grid} reports mean WER over the six atypical corpora across the full granularity-by-capacity-by-vocabulary sweep.
\begin{table}[tb]
\caption{Mean WER over the six atypical corpora by tokenizer family, encoder size, and tokenizer vocabulary size. Lower is better (bold = lowest 1B WER per family); $\Delta_{512}$ is the 300M$\to$1B change at vocabulary 512 (negative $=$ improvement).}
\label{tab:grid}
\centering
\footnotesize
\setlength{\tabcolsep}{2pt}
\begin{tabular}{@{}l cccc cccc @{\hspace{5pt}}c@{}}
\toprule
 & \multicolumn{4}{c}{300M} & \multicolumn{4}{c}{1B} & \\
\cmidrule(lr){2-5} \cmidrule(lr){6-9}
Family & 256 & 512 & 1024 & 2048 & 256 & 512 & 1024 & 2048 & $\Delta_{512}$ \\
\midrule
german-BPE            & 39.2 & 39.3 & 43.5 & 41.7 & 48.1 & \textbf{42.6} & 44.0 & 42.6 & $+3.4$ \\
soft-syll.\ (no sep)  & 40.5 & 41.4 & 41.3 & 44.1 & 40.4 & \textbf{37.6} & 48.2 & 44.5 & $-3.8$ \\
budgetchunk           & 42.4 & 42.8 & 41.2 & 44.0 & 38.6 & \textbf{36.7} & 39.8 & 43.4 & $-6.1$ \\
syllable-BPE          & 39.9 & 41.9 & 41.8 & 43.9 & 34.6 & \textbf{33.7} & 38.5 & 42.5 & $-8.2$ \\
soft-syllable-BPE     & 42.3 & 41.8 & 43.2 & 43.4 & 34.4 & \textbf{31.6} & 35.2 & 39.5 & $-10.2$ \\
multichunk-BPE        & 42.4 & 40.9 & 43.9 & 43.9 & \textbf{34.2} & 34.7 & 36.1 & 37.6 & $-6.2$ \\
syllable-unit         & 45.1 & 42.4 & 44.0 & 45.3 & 41.2 & \textbf{39.7} & 42.6 & 44.4 & $-2.7$ \\
\bottomrule
\end{tabular}
\end{table}
\begin{table}[tb]
\addtocounter{table}{1}
\caption{Paired bootstrap 95\% CIs ($B=10{,}000$, recordings resampled within corpus) for the central contrasts; WER points at vocabulary 512, six-corpus mean unless noted. Cell-level CI half-widths: 1.2--1.7 points (Table~\ref{tab:grid}), 0.2--0.5 (Table~\ref{tab:verbmobil}).}
\label{tab:cis}
\centering
\footnotesize
\setlength{\tabcolsep}{3pt}
\begin{tabular}{@{}l r l@{}}
\toprule
Contrast & Point & 95\% CI \\
\midrule
Interaction (german $-$ soft-syll., 1B $-$ 300M) & 13.5 & [12.7; 14.4] \\
\quad weakest corpus (Park) & 6.8 & [5.5; 8.2] \\
\quad on Verbmobil (Table~\ref{tab:verbmobil}) & 9.0 & [8.8; 9.3] \\
german-BPE $-$ soft-syllable-BPE at 1B & 11.0 & [10.3; 11.7] \\
german-BPE $-$ soft-syllable-BPE at 300M & $-2.6$ & [$-3.0$; $-2.1$] \\
\midrule
\multicolumn{3}{@{}l}{\emph{300M$\to$1B change ($\Delta_{512}$, Table~\ref{tab:grid}; negative $=$ better)}} \\
german-BPE & $+3.4$ & [$+2.6$; $+4.1$] \\
soft-syll.\ (no sep) & $-3.8$ & [$-4.2$; $-3.3$] \\
budgetchunk & $-6.1$ & [$-6.7$; $-5.5$] \\
syllable-BPE & $-8.2$ & [$-8.7$; $-7.6$] \\
soft-syllable-BPE & $-10.2$ & [$-10.7$; $-9.7$] \\
multichunk-BPE & $-6.2$ & [$-6.8$; $-5.7$] \\
syllable-unit & $-2.7$ & [$-3.6$; $-1.8$] \\
omni-vocab (char) & $-12.7$ & [$-13.2$; $-12.1$] \\
\bottomrule
\end{tabular}
\end{table}
\addtocounter{table}{-2}
At 300M granularity and tokenizer vocabulary size have little effect: the families span only about six WER points (39.2--45.3) and no tokenizer vocabulary size is consistently best.
At 1B the finer and syllabic families improve and separate from the byte-pair baseline, which does not: german-BPE stays at 42.6 WER while soft-syllable-BPE reaches 31.6 (vocabulary 512).
Within each family no 1B configuration improves on vocabulary 512: enlarging it to 1024 or 2048 leaves german-BPE flat and raises the finer families' WER, so a larger encoder does not call for a larger tokenizer vocabulary.
Broken down by corpus, the crossover is not an averaging artifact: at vocabulary 512 german-BPE has the highest WER on every corpus at 1B, while a syllable family attains the lowest on five of the six corpora (the character-level omni-vocab edges Parkinson by 0.3 points).
The same pattern holds on conversational Verbmobil dialog, a second and unrelated out-of-domain mode (Table~\ref{tab:verbmobil}): at vocabulary 512 coarse german-BPE is worst at 1B (42.4 WER) and the finer families sit well below it, and the tokenizer vocabulary optimum replicates too -- the finer families peak at a small tokenizer vocabulary (256--512) and degrade at larger sizes, while german-BPE stays flat across vocabularies.
The dissociation is thus mode-invariant, though the best fine unit shifts with the material: on the lexical, spontaneous Verbmobil speech the character-level omni-vocab slightly edges the syllable families (33.2 vs.\ 34.7 WER at 1B), whereas on the sub-lexical clinical material the syllable units have the lowest WER.
In-domain systems of the project era, trained on 61.5\,h of Verbmobil speech and decoded with a trigram language model, reached 22--25\% WER \cite{kanthak2000fastsearch}; we use the corpus in a deliberately harder role -- strictly out of domain and without a language model.

\begin{table}[tb]
\caption{Out-of-domain WER on conversational Verbmobil dialog (orthographic reference), across the full vocabulary sweep; bold = lowest 1B per family. omni-vocab is the fixed character vocabulary and has no vocabulary axis.}
\label{tab:verbmobil}
\centering
\footnotesize
\setlength{\tabcolsep}{2pt}
\begin{tabular}{@{}l cccc cccc@{}}
\toprule
 & \multicolumn{4}{c}{300M} & \multicolumn{4}{c}{1B} \\
\cmidrule(lr){2-5} \cmidrule(lr){6-9}
Family & 256 & 512 & 1024 & 2048 & 256 & 512 & 1024 & 2048 \\
\midrule
german-BPE            & 45.2 & 45.1 & 49.1 & 46.9 & 41.6 & 42.4 & 45.2 & \textbf{41.3} \\
soft-syll.\ (no sep)  & 47.2 & 46.9 & 47.6 & 50.6 & 40.4 & \textbf{38.1} & 44.2 & 42.4 \\
budgetchunk           & 46.3 & 47.3 & 47.9 & 47.8 & \textbf{37.7} & 40.0 & 41.8 & 44.7 \\
syllable-BPE          & 44.3 & 44.8 & 45.4 & 46.0 & 34.9 & \textbf{34.4} & 37.4 & 43.0 \\
soft-syllable-BPE     & 48.3 & 46.4 & 48.8 & 46.7 & 35.1 & \textbf{34.7} & 35.1 & 38.4 \\
multichunk-BPE        & 47.1 & 45.1 & 47.4 & 45.1 & 35.4 & \textbf{35.3} & 36.5 & 38.9 \\
syllable-unit         & 48.9 & 47.2 & 50.3 & 48.1 & \textbf{39.0} & 40.3 & 43.2 & 44.3 \\
omni-vocab (char)     & \multicolumn{4}{c}{46.3} & \multicolumn{4}{c}{\textbf{33.2}} \\
\bottomrule
\end{tabular}
\end{table}
External systems serve as a secondary reference rather than a leaderboard: applied zero-shot, the off-the-shelf Omnilingual ASR models reach a low mean on clean and lexical material (1B: 26.1 over the six corpora) but their error rises on motor speech (Sec.~\ref{sec:atypical}), while the size- and paradigm-matched xlsr-53-german, mms-1b-all, and whisper-small baselines span 28.7--37.3 mean WER.

\FloatBarrier
\section{Limitations}
\label{sec:limitations}
We compare exactly two encoder sizes, so the granularity-by-capacity effect is a double dissociation between these two points rather than a continuous scaling law: we neither locate where the dependence changes sign nor rule out non-monotonic behavior between or beyond them.
Our confidence rests on consistency rather than on a fitted curve: at the near-optimal tokenizer vocabulary the crossover holds on all six corpora, and the mean direction is preserved across the vocabulary grid, though it weakens and grows noisier at the largest sizes.
The families differ in segmentation, separator token and TPW at once, so we claim that the optimal tokenizer \emph{family} is capacity-set rather than isolating a single cause; a separator ablation nonetheless favors the separator across tokenizer vocabulary sizes at 1B.
WER and CER agree in direction, but german-BPE flatters WER relative to CER at 1B, so we state the metric with each claim.
Our results are established for German and CTC fine-tuning only. Their generalizability to other languages and decoder-based architectures remains to be investigated.
Finally, our systems are fine-tuned only on read speech, and an off-the-shelf billion-parameter multilingual model can exceed them on the aggregate of the cleaner corpora; our claim concerns the granularity-by-capacity crossover and its concentration on motor speech, not a state-of-the-art result.

\section{Conclusion}
For German SSL+CTC speech recognition, the best subword granularity is not fixed but set by encoder capacity, opposite to the usual pairing of larger models with coarser units: at 300M the tokenizer has little effect, whereas at 1B the finer syllable units improve while the byte-pair baseline alone degrades.
Tokenizer vocabulary size does not co-scale either -- contrary to the text-model expectation that larger models use larger vocabularies -- and a tokenizer's training-corpus TPW predicts, before any evaluation, whether it will benefit from the larger encoder.
The gain is not uniform but concentrates on the hardest material -- motor speech and the most impaired speakers -- so we read it less as a blanket recommendation than as evidence that, when tokenizing at 1B scale, syllable granularity is a design choice worth revisiting for robustness on atypical speech.

\section*{Acknowledgments}
Funded by the Deutsche Forschungsgemeinschaft (DFG) -- Project Number 549142762 -- FIP 160.

\end{document}